\documentclass[10pt,twocolumn,letterpaper]{article}
\usepackage[pagenumbers]{cvpr}
\usepackage{microtype}
\usepackage{array}
\usepackage{tabularx}

\newcolumntype{Y}{>{\raggedright\arraybackslash}X}

\definecolor{cvprblue}{rgb}{0.21,0.49,0.74}
\usepackage[pagebackref,breaklinks,colorlinks,allcolors=cvprblue]{hyperref}
\usepackage{multirow}
\usepackage{xcolor}
\usepackage[table]{xcolor}
\definecolor{oursblue}{RGB}{235,246,250}

\def\confName{CVPR}
\def\confYear{2027}
\title{WorldGPT: Geometry-Grounded Video Synthesis with \\Revisit Consistency and Input Fidelity}
\author{
    Man Jiang$^{1}$ \enspace
    Zhenshan Tan$^{2}$ \enspace
    Jialin Guan$^{2}$ \enspace
    Deyi Ji$^{4}$ \enspace
    Qi Zhu$^{4}$ \enspace
    Tianrun Chen$^{4}$ \enspace
    Lanyun Zhu$^{6}$\\
    Xingyu Zhu$^{5}$ \enspace
    Xianyi Chen$^{2}$ \enspace
    Qi Cui$^{2}$ \enspace
    Cheng Chen$^{3}$ \enspace
    Yi Tan$^{3}$ \enspace
    Yanbin Hao$^{1}$\\[3pt]
    {\small
    $^{1}$Hefei University of Technology \quad
    $^{2}$Nanjing University of Information Science and Technology}\\
    {\small
    $^{3}$Nanyang Technological University \quad
    $^{4}$Moxin Technology}\\
    {\small
    $^{5}$National University of Singapore \quad
    $^{6}$Tongji University}
}
\makeatletter
\apptocmd{\@maketitle}{%
    \par
\noindent
\begin{minipage}{\textwidth}
    \centering
    \includegraphics[
        width=\textwidth
    ]{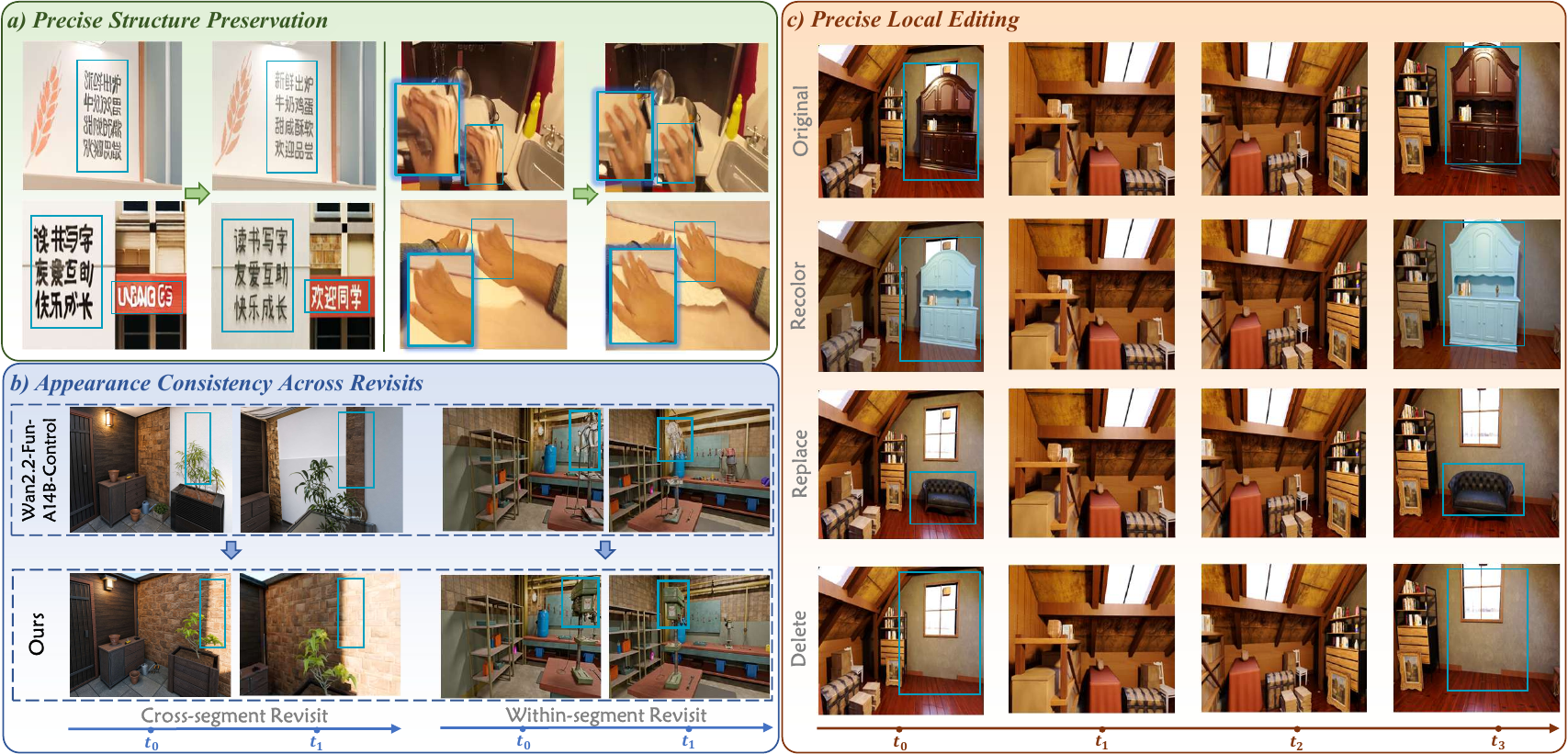}
    \captionof{figure}{Our results demonstrate precise structure preservation, precise local editing, and consistent appearance across cross-segment and within-segment revisits.  Arrows labeled with $t_0,t_1,\ldots$ indicate temporal progression, and cyan boxes highlight the regions of interest.
    }
    \label{fig:teaser}
\end{minipage}
\par
\vspace{0.5em}%
}{}{%
    \PackageError{CVPR}{Failed to patch \string\@maketitle}{}%
}
\makeatother
\begin{document}
\maketitle
\begin{abstract}
Executable 3D worlds provide a controllable interface for video synthesis, with scene programs specifying geometry, motion, and camera trajectories. Translating these specifications into realistic videos requires preserving fine input structures and maintaining previously generated appearance across scene revisits. We present WorldGPT, a geometry-grounded video synthesis framework, together with a dataset suite for learning and evaluating both capabilities. The suite contains over 24K examples spanning text preservation, hand preservation, and appearance consistency. It combines rendered scenes with real hand videos, providing paired guidance and target videos, region annotations, aligned text-editing pairs, and paired trajectories through static and dynamic worlds. WorldGPT strengthens text and hand preservation through region-aware flow-matching supervision, emphasizing small but structurally important regions. For revisit consistency, geometry-addressed appearance memory uses known geometry and persistent surface correspondences to align historical appearance with target views. Validity filtering ensures reliable appearance reuse, without requiring geometry re-estimation from generated images. WorldGPT also supports local text and object editing through scene controls and appearance memory. Compared with the original Wan control model, WorldGPT improves hand keypoint PCK and text exact-match accuracy by 21.27 and 10.35 percentage points, respectively, and reduces cross-segment RGB mean absolute error by 64.9\% on static scenes and 62.0\% on dynamic scenes.
\end{abstract}

\section{Introduction}
\label{sec:introduction}
Recent advances in language-driven scene construction have made it increasingly feasible to translate visual intent into executable 3D worlds~\cite{hu2024scenecraft,ricouard2026astra}. A creator can specify objects, geometry, motion, and camera trajectories in a scene program and render
the resulting world. Rendered scene conditions can then guide a generative video model in synthesizing realistic
appearance~\cite{liang2025diffusionrenderer,xu2026proxy2world,chen2026video}. This suggests a flexible workflow: build a world, then film it. The scene program provides explicit control over content and events, while the video model synthesizes visual details that would otherwise require extensive manual authoring.

Realizing this workflow requires two complementary forms of preservation. 
Input fidelity requires the generated video to retain fine structures explicitly specified by the scene program. A sign should preserve its characters, and a hand should preserve its intended finger configuration, even as the model enriches visual appearance. Revisit consistency requires a previously observed surface to retain its generated appearance when it reappears or is viewed along another camera trajectory. A video may follow the intended layout and motion while changing a sign’s wording or a revisited object’s texture. Such errors weaken the connection between the executable world and its visual realization.

Existing approaches provide useful components for this workflow but leave both requirements incompletely addressed.
Geometry-conditioned video models use rendered controls to guide scene layout and motion~\cite{xu2026proxy2world,chen2026video}, yet geometry conditioning alone does not ensure precise local preservation.
Under a spatially averaged training objective, small text and hand regions contribute little to the overall loss, even when errors substantially alter character identity or hand configuration.
For appearance consistency, memory-based methods retrieve historical observations using view information or estimated geometry~\cite{xiao2025worldmem,li2025vmem}.
Recent approaches further use geometric correspondences to align historical information or route attention to relevant memory features~\cite{shen2026lyra2,yang2026gear,yu2026mosaicmem}. However, when correspondences depend on estimated geometry, reconstruction errors can lead to incorrect associations between source appearance and target locations.

Training and evaluating these capabilities also requires appropriately structured data. Fine-grained input preservation calls for aligned guidance and target videos, together with annotations that identify the regions requiring precise supervision. Revisit consistency calls for repeated observations of the same world and reliable correspondences between surfaces across time and viewpoints. These requirements motivate contributions in data construction and model design. We therefore introduce \textbf{WorldGPT} and a dataset suite for input-faithful and revisit-consistent video synthesis.

The dataset suite contains 24,030 examples: 5,110 text clips, 10,000 hand clips, and 8,920 pairs of camera trajectories through shared executable worlds. It combines rendered Blender scenes with real hand videos curated from EgoDex. The text and hand subsets provide paired guidance and target videos with per-frame region masks. Text scenes additionally include aligned variants with different text content and appearance, supporting localized text-editing supervision. The consistency subset covers static and dynamic worlds, with overlapping trajectories designed to revisit surfaces within a segment and observe shared content across segments. Known geometry and camera parameters in these worlds enable correspondence-based evaluation.
For input fidelity, region-aware flow-matching supervision supplements the global objective with losses over annotated text and hand regions.
For revisit consistency, geometry-addressed appearance memory uses known geometry, camera parameters, and persistent surface identities to retrieve and align historical appearance with target views.
The aligned memory is encoded and filtered for validity before being integrated into the video generator, allowing it to reuse available visual evidence while synthesizing regions without valid memory.

Our contributions are as follows:
\begin{itemize}
    \item We construct a dataset suite with over 24K examples for fine-grained input preservation and appearance consistency. Paired guidance and target videos, region annotations, aligned text variants, and shared-world trajectory pairs support training and evaluation.

    \item We propose WorldGPT, a geometry-grounded video synthesis framework that combines region-aware structural supervision with geometry-addressed appearance memory. These mechanisms guide the preservation of specified local structures and the reuse of historical appearance across revisits and viewpoints.

    \item We evaluate text and hand fidelity and assess revisit consistency separately in static and dynamic scenes. Compared with the original Wan control model, WorldGPT improves hand PCK and text exact-match accuracy by 21.27 and 10.35 percentage points and reduces cross-segment RGB mean absolute error by 64.9\% and 62.0\% on static and dynamic scenes, respectively. Qualitative results further demonstrate local text and object editing.
\end{itemize}
\begin{figure*}[!t]
\centering
\includegraphics[width=\textwidth,]{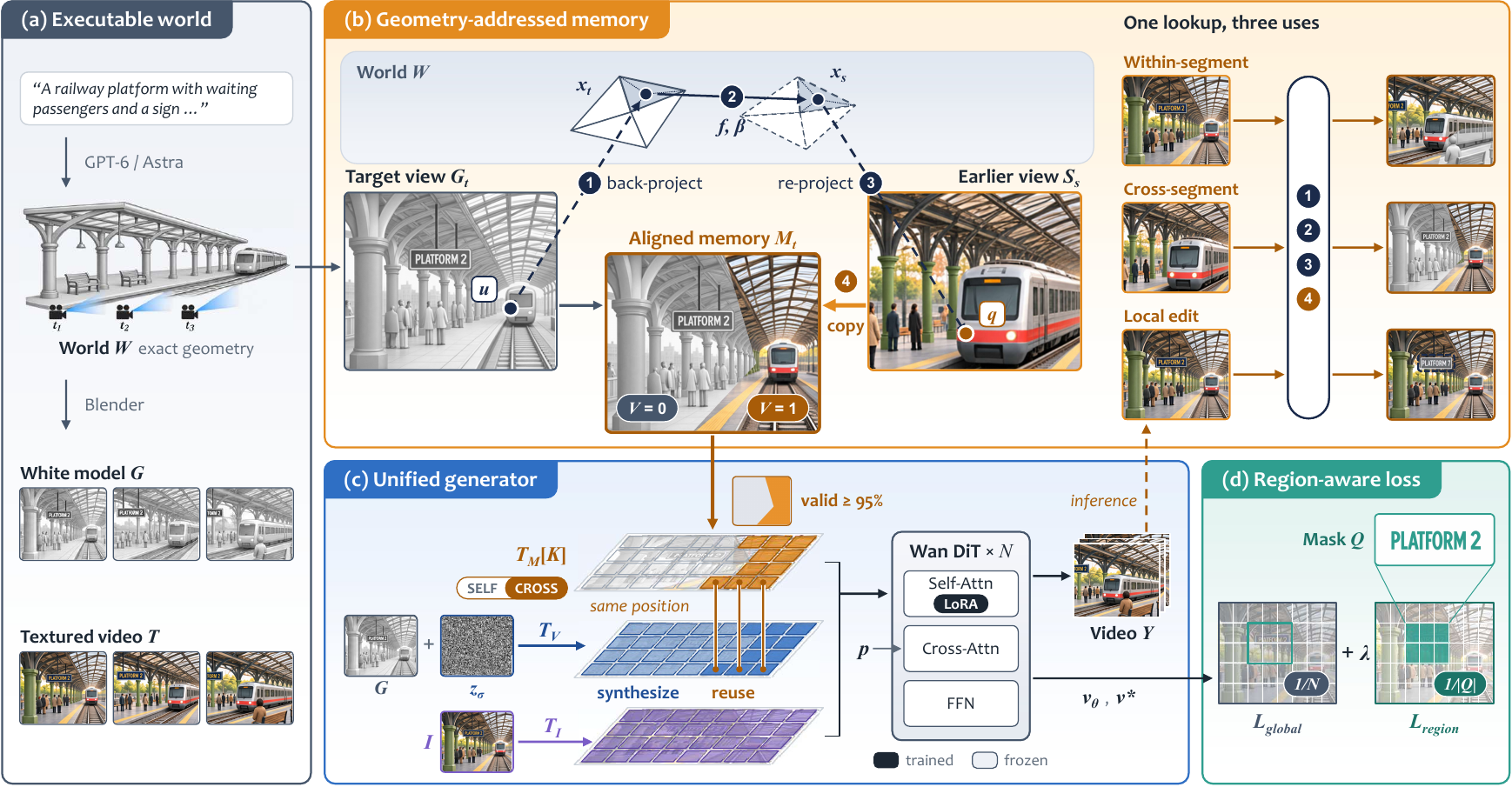}
\caption{
\textbf{Overview of WorldGPT.}
(a) An executable world provides white-model guidance
and rendered training targets.
(b) Historical appearance is aligned to target views,
with invalid correspondences and edited regions excluded
from memory.
(c) The generator reuses valid memory features while
synthesizing regions without valid memory.
(d) Region-aware flow-matching supervision emphasizes
text and hand regions, with text illustrated here.
}
\label{fig:method}
\end{figure*}
\section{Related Work}
\label{sec:related}

\paragraph{Programmatic worlds and generative rendering.}
SceneCraft~\cite{hu2024scenecraft} synthesizes Blender scenes through an LLM agent, including applications to controlled video generation. Recent GPT-6/Astra~\cite{openai2026gpt6astra} demonstrations further illustrate an iterative workflow of code execution, rendered inspection, and scene revision~\cite{ricouard2026astra}. DiffusionRenderer~\cite{liang2025diffusionrenderer} studies inverse and forward rendering with video diffusion models. Geometry-conditioned approaches further use scene proxies or
animated geometry to guide video generation~\cite{xu2026proxy2world,chen2026video}. These works establish important components of a world-first pipeline. Building on these capabilities, we focus on using executable worlds to guide video generation while preserving explicitly specified fine structures and previously generated appearance across views and text edits.

\paragraph{Fine-grained structural preservation.}
AnyText~\cite{tuo2024anytext} uses glyph and position conditions
together with text perceptual supervision for image text generation
and editing. AnyText2~\cite{tuo2024anytext2} extends this control to attributes such as font and color. HandRefiner~\cite{lu2024handrefiner} corrects malformed hands in
generated images through geometry-guided conditional inpainting.
These methods address text synthesis or hand correction in images.
We study the preservation of text and hand configurations specified
in the input throughout video generation, using targeted paired
training data and regional supervision.

\paragraph{Multi-view and persistent video generation.}
SynCamMaster~\cite{bai2025syncammaster} synchronizes videos across views through multi-view feature interaction.
WorldDirector~\cite{wang2026worlddirector} combines 3D object and camera trajectory planning with persistent dynamic object
memory. WorldMem~\cite{xiao2025worldmem} retrieves historical
observations using view states, while VMem~\cite{li2025vmem} indexes past views with surfels derived from estimated geometry.
Recent methods use geometry for history retrieval,
correspondence-based attention, and memory
alignment~\cite{shen2026lyra2,yang2026gear,yu2026mosaicmem}.
Unlike approaches that estimate or reconstruct geometry from
generated observations, our approach uses known geometry,
camera parameters, and surface identities of executable worlds
to establish correspondences across views, including rigidly
moving and deforming surfaces. We use these correspondences to
construct aligned and validity-filtered appearance memory for
subsequent generation.

\section{Method}
\label{sec:method}
\subsection{An Executable-World Interface}
\label{sec:interface}

We represent the world to be generated as an executable scene
program $W$, containing scene geometry, object identities, camera
trajectories, motion, and any explicitly specified appearance.
Given a camera trajectory $\pi$, a renderer produces a white-model guidance video $G(W,\pi)$ and ground-truth textured video $T(W,\pi)$. The same scene program supports observations from multiple viewpoints. Conditioned on an appearance reference image $I$, a textual prompt $p$,
and optional appearance memory $\mathcal M$, the video model generates
\begin{equation}
Y \sim p_\theta\left(Y \mid G(W,\pi), I, p, \left[\mathcal M \right]\right).
\label{eq:interface}
\end{equation}
The white-model guidance video provides structure, while the reference image and memory supply appearance information. The model synthesizes the remaining visual content.

We focus on two objectives.
\emph{Input fidelity} requires generated videos to preserve explicitly
specified structural details, such as glyph shapes and hand
poses.
\emph{Revisit consistency} requires the same surface to retain its previously generated appearance when it reappears or is observed from another viewpoint.
Figure~\ref{fig:method} provides an overview of our framework.
\subsection{Dataset Construction}
\label{sec:dataset}
\paragraph{Text and hand data.} 
Each example contains a target video $T$, a white-model guidance $G$, and region masks $Q$ for additional text or hand supervision. For text data, each scene has multiple versions with different text and appearance. For text-editing memory, we select an aligned source--target pair $W_s, W_t$ under a shared camera trajectory $\pi$:
$d_{\mathrm{text}} = \left(\pi,\{(W_i,T_i,G_i,Q_i)\}_{i\in\{s,t\}}\right).$
In CROSS mode, their observations are used to construct text-editing memory. Hand data are represented
as $d_{\mathrm{hand}}=(T, G, Q)$. Together, they form $\mathcal D_{\mathrm{accuracy}}$.

\paragraph{Consistency data.} Each example consists of a shared scene program $W$ and two camera trajectories $\pi_i$, $i\in\{A,B\}$, together with their corresponding textured videos $T_i$ and white-model videos $G_i$: $d_{\mathrm{consistency}} = \left(W,\{(\pi_i,T_i,G_i)\}_{i\in\{A,B\}}\right).$
These examples collectively form the consistency dataset \(\mathcal D_{\mathrm{consistency}}\).

\subsection{Data Preprocessing}
\label{sec:preprocess}
\subsubsection{Appearance Memory Construction}
We construct appearance memory for consistency data and text data in CROSS mode. For consistency data, scene geometry establishes surface correspondences between the source and target observations. For text data, the aligned source--target pair in $d_{\mathrm{text}}$ provides frame-by-frame pixel correspondences. 
In both cases, we construct a memory video $M$ aligned with the target view and a pixel-wise validity mask $V$. Valid pixels in $M$ carry appearance from the source textured video, while invalid pixels are filled with the target white-model guidance. The memory video and validity mask then undergo the same encoding and filtering procedure.
\paragraph{Consistency memory.} For a pixel $u$ in target frame $t$, we back-project its depth to a world-space point $\mathbf{x}_t(u)$. 
For a static surface, this point remains fixed across frames. 
For a dynamic surface with stable mesh topology, we use the
triangle containing the point and its barycentric coordinates
to recover its position in source frame $s$:
\begin{equation}
    \mathbf{x}_s(t,u)=
    \begin{cases}
        \mathbf{x}_t(u), & \text{static},\\[2pt]
        \displaystyle\sum_{k=1}^{3}
        \beta_k(t,u)\,\mathbf{v}_{f(t,u),k}^{\,s},
        & \text{dynamic},
    \end{cases}
\end{equation}
where $f(t,u)$ is the triangle, $\beta_k(t,u)$ are its barycentric coordinates, and $\mathbf{v}_{f,k}^{\,s}$ is its $k$-th vertex position in frame $s$.
We project the point into candidate source frames in
chronological order and select the earliest valid match,
checking image bounds, depth, object identity, and surface
validity. Surfaces with unreliable correspondence, such as
those with changing topology or degenerate triangles, are
excluded. Let $s(t,u)$ and $\mathbf q(t,u)$ denote the
selected frame and image coordinates. We construct $M$ from
the source video $S$ as
\begin{equation}
    M_t(u)=
    \begin{cases}
        \operatorname{Bilinear}
        \left(S_{s(t,u)},\mathbf{q}(t,u)\right), &V_t(u)=1,\\
        G_t(u), &V_t(u)=0.
    \end{cases}
\end{equation}
Both memory types target trajectory B. \textbf{Cross-segment
memory} searches all frames of $T_A$. \textbf{Within-segment
memory} searches the first 41 frames of $T_B$, using only source frames $s<t$ for each target frame $t$. During training, both memories are constructed from rendered textured videos.

\paragraph{Edit-aware memory.} 
For an aligned text source--target pair, we construct an edit mask from the difference between $G_s$ and $G_t$. Outside the mask, $M$ takes appearance from $T_s$ and $V=1$; inside, $M$ is filled with $G_t$ and $V=0$, suppressing source appearance in the edit region.

\subsubsection{Memory Encoding and Validity Filtering}
We encode the complete memory video $M$ with a frozen VAE to obtain latents $\mathbf{z}_M$. To limit invalid content, we compute the valid pixel fraction in the RGB spatiotemporal block associated with each token:
\begin{equation}
    K_j=
    \mathbf 1
    \left[
    \operatorname{AvgPool}(V)_j\ge0.95
    \right]
\end{equation}
The model projects $\mathbf{z}_M$ into memory tokens using its existing reference-image projection layer. Only tokens with $K_j=1$ and their corresponding spatiotemporal positional encodings are retained as the appearance memory condition.

\subsection{Training}
\label{sec:training}
We build on Wan2.2-Fun-A14B-Control~\cite{aigc_apps_VideoX_Fun_2026}, freezing its pretrained parameters and training only LoRA parameters in self-attention and two mode embeddings for SELF and CROSS. The high- and low-noise experts
are trained separately. Given a target video $T$, we obtain clean latents $\mathbf{z}_0=\operatorname{Enc}(T)$ using a frozen VAE. Following the base scheduler, we sample $\boldsymbol{\epsilon}\sim\mathcal N(0,\mathbf I)$ and construct
\begin{equation}
    \mathbf{z}_\sigma=(1-\sigma)\mathbf{z}_0+\sigma\boldsymbol{\epsilon},\qquad \mathbf{v}^*=\boldsymbol{\epsilon}-\mathbf{z}_0.
\end{equation}
The conditioning $c$ includes $G$, the first frame of $T$, and a text prompt. In CROSS mode, it also includes appearance memory. The model predicts $\mathbf{v}_\theta(\mathbf{z}_\sigma,\sigma,c)$. Let $E_i$ be
the channel-averaged squared velocity error at latent position $i$. The global flow-matching loss is
\begin{equation}
    \mathcal L_{\mathrm{global}}=\frac1N\sum_{i=1}^{N}E_i.
\end{equation}
where $N$ is the number of spatiotemporal latent positions.

\subsubsection{Preserving Input Structure}
\label{sec:input_faithful}
White-model guidance explicitly specifies letter shapes and hand poses. However, these structures typically occupy only a small portion of the frame, limiting their contribution to the global average loss. To strengthen their supervision, we downsample $Q$ to the latent resolution using spatiotemporal max pooling, obtaining $\widetilde Q$. For a nonempty mask, we compute the mean prediction error within the marked region in addition to the global flow-matching loss:
\begin{equation}
    \mathcal L_{\mathrm{region}} = \frac{\sum_i \widetilde Q_iE_i}{\sum_i \widetilde Q_i}.
\end{equation}
We combine it with the global loss:
\begin{equation}
    \mathcal L_{\mathrm{fidelity}} = w(\sigma)
\frac{
\mathcal L_{\mathrm{global}}
+\lambda\mathcal L_{\mathrm{region}}
}{
1+\lambda
},
\qquad \lambda=2
\end{equation}
where $w(\sigma)$ is the timestep weight of the scheduler. The global term supervises denoising across the entire target video, while the region term strengthens supervision in text and hand regions. When the mask is empty, we use only the weighted global flow-matching loss.

\subsubsection{Learning Appearance Consistency}
\label{sec:revisit_consistent}
To encourage consistent appearance when the same surface is observed across time or viewpoints, we use the memory constructed in Section 3 as an additional condition and train the model to generate the target video using source appearance. Training involves two modes: SELF generates videos conditioned on white-model guidance, a first-frame reference, and a text prompt, without memory; CROSS additionally incorporates appearance memory.
\paragraph{Memory integration.} 
In CROSS mode, we concatenate retained memory, reference image, and noisy video tokens:
\[
[\mathcal T_I\mid\mathcal T_M[K]\mid\mathcal T_V],
\]
where $\mathcal T_I$ and $\mathcal T_V$ denote reference and video tokens, respectively, and $\mathcal T_M[K]$ denotes retained memory tokens. Since memory aligns with the target video, corresponding memory and video tokens share spatiotemporal positional encodings.

To distinguish the two modes, we add a learnable SELF or CROSS embedding to each target-video token. Both embeddings are initialized to zero. The tokens jointly participate in the model's existing self-attention; only the target-video latents are noised and supervised.

\paragraph{Training supervision.} For consistency data, both modes use the rendered textured video $T_B$ as the training target. They are conditioned on $G_B$, the first frame $I_B$ of $T_B$, and a text prompt $p$. CROSS additionally uses either cross-segment or
within-segment memory:
\begin{equation}
\small
\begin{aligned}
    c_{\mathrm{SELF}}
    &= (G_B,I_B,p,\mathrm{SELF}), \\
    c_{\mathrm{CROSS}}^{\,r}
    &= (G_B,I_B,p,\mathcal M_r,\mathrm{CROSS}),
    \quad r\in\{A,B_{\leq41}\}.
\end{aligned}
\end{equation}
where $\mathcal M_A$ is constructed from $T_A$ and
$\mathcal M_{B_{\leq41}}$ from the first 41 frames of $T_B$.
Both are aligned with the target view and filtered using $K$.

We alternate between SELF and CROSS. In CROSS mode, the two
memory types are selected with equal probability. Let $\ell_B(c)=w(\sigma)\mathcal L_{\mathrm{global}}(c)$ denote the weighted loss for $T_B$ under conditioning $c$. The consistency objective is
\begin{equation}
\footnotesize
\mathcal L_{\mathrm{consistency}}
= \mathbb E_{d,\sigma,\epsilon}\left[
\tfrac12\ell_B(c_{\mathrm{SELF}})
+\tfrac14\sum_{r\in\{A,B_{\leq41}\}}
\ell_B(c_{\mathrm{CROSS}}^{\,r})
\right].
\end{equation}
In practice, one mode and memory type are selected for each
consistency example, requiring one prediction.

For text examples with editing memory, CROSS and SELF are selected with equal probability. Both
modes use the target version's first frame as reference and
are supervised by $\mathcal L_{\mathrm{fidelity}}$. In CROSS
mode, the editing memory provides source appearance outside
the detected edit region, while the target guidance specifies
the desired text.
\section{Experiments}
\label{sec:experiments}
We describe our datasets, present qualitative results on structure preservation, precise local editing, and revisit consistency, and then detail the quantitative evaluation protocols.
\subsection{Datasets}
\label{sec:experimental_setup}
\begin{figure}[t]
\centering
\includegraphics[width=\columnwidth,]{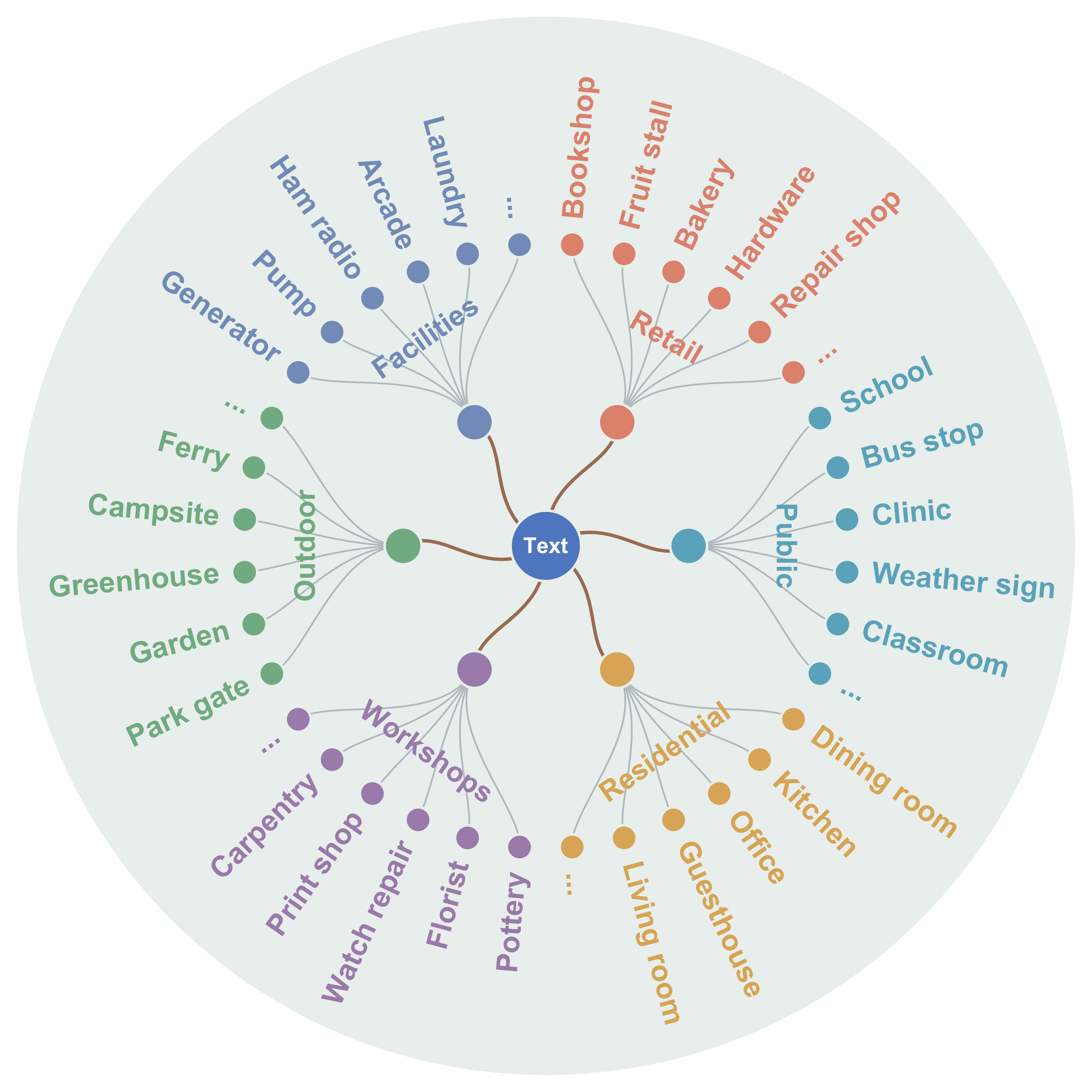}
\caption{
    \textbf{Categories of the text dataset.}
    Inner nodes denote broad scene categories, and outer nodes show
    representative scenes. Ellipses indicate additional scenes
    within each category.
}
\label{fig:dataset_text}
\end{figure}

We construct three datasets for precise structure preservation
and appearance consistency. Together, they contain over 24K samples:
5,110 text clips, 10,000 hand clips, and 8,920 consistency examples, where each consistency example contains a pair of trajectories. Each clip is paired with a textured RGB video and a white-model guidance video rendered along the same camera trajectory. All videos contain 81 frames at 16 fps and have a resolution of $576 \times 320$.
\paragraph{Precise structure data.}
We construct the text dataset from diverse Blender scenes, including public spaces, indoor environments, workshops, and other everyday settings. Figure~\ref{fig:dataset_text} illustrates representative scene categories. Each scene provides approximately 50 video samples with variations in text content and appearance. These aligned scene versions allow us to form source--target pairs for text-editing
training. We construct the hand dataset from continuous EgoDex
segments~\cite{hoque2026egodex} with visible hand activity. For both datasets, we generate per-frame masks of visible text or hand regions for region-aware supervision.

\begin{figure*}[ht]
\centering
\includegraphics[width=\textwidth,]{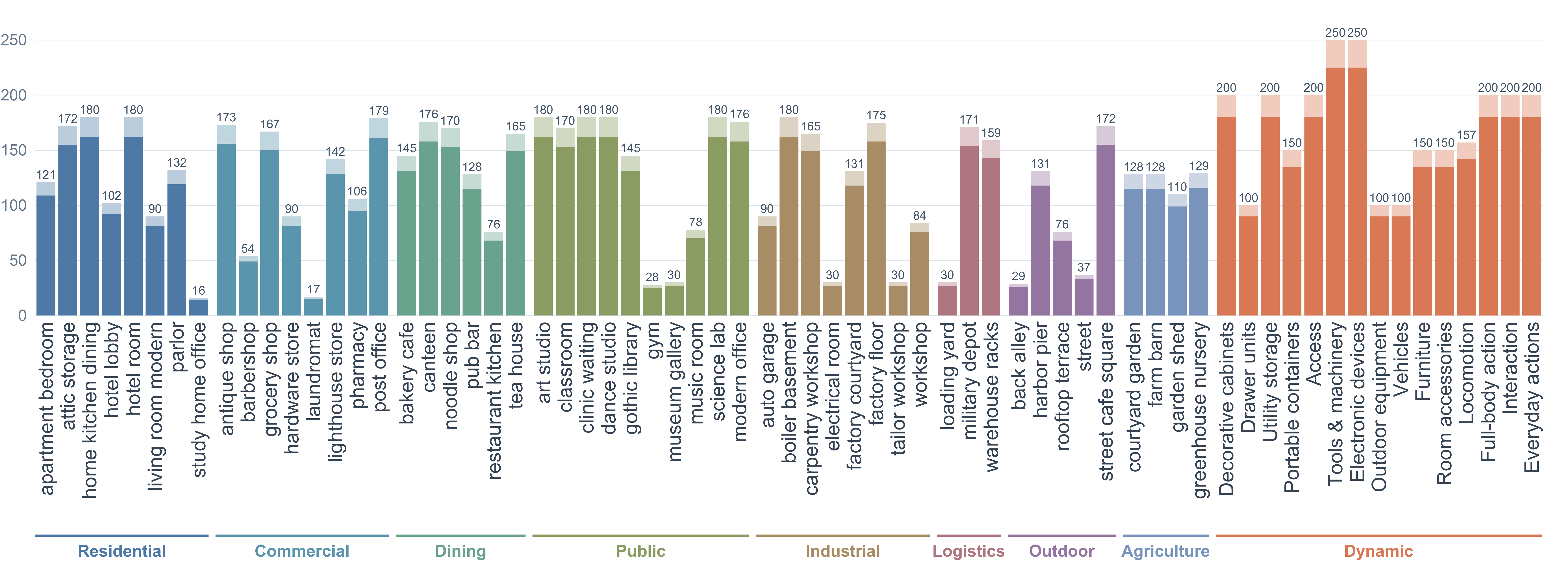}
\caption{
    \textbf{Composition of the consistency dataset.}
    Bars show the number of trajectory pairs for each static scene
    or dynamic object category. Dark and light shades denote the
    training and evaluation splits, respectively.
}
\label{fig:dataset_consis}
\end{figure*}

\paragraph{Consistency data.}
We construct consistency data from executable Blender worlds
containing static scenes and dynamic scenes with moving objects. For dynamic scenes, we introduce different types of objects and animate them within the world. We define two camera trajectories for each world, designed to observe shared scene content from different viewpoints and revisit previously observed regions within a trajectory. Figure~\ref{fig:dataset_consis} shows the dataset composition:
Static examples are organized by scene type, while dynamic examples are grouped by object function.

\subsection{Qualitative Demonstrations}
\label{sec:demos}
\begin{figure*}[ht]
\centering
\includegraphics[width=\textwidth,]{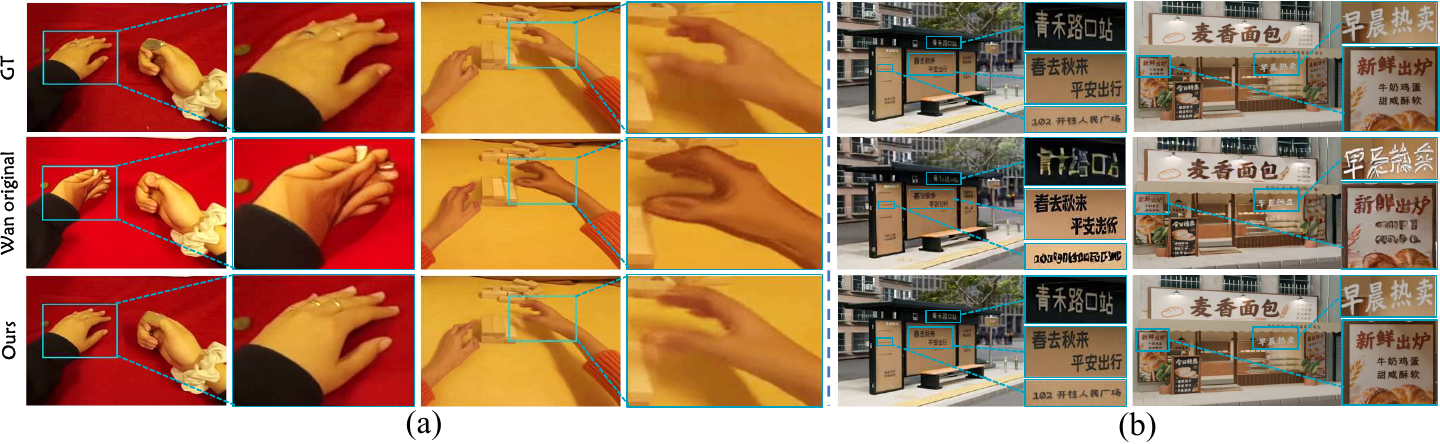}
\caption{\textbf{Qualitative comparison of hand and text preservation.} Compared with Wan original, our method more closely matches GT in (a) hand poses and finger configurations and (b) text content and character shapes. Enlarged regions highlight the local differences.}
\label{fig:text_hand_comparison}
\end{figure*}

\paragraph{Input-Faithful generation.}
Fig.~\ref{fig:text_hand_comparison} compares ground-truth (GT) reference frames, the Wan baseline, and WorldGPT (Ours). In the hand examples (a), Wan alters hand shapes and poses, notably curling the extended fingers in the first example, whereas WorldGPT more closely preserves the hand configurations in GT. In the text examples (b), Wan produces distorted characters on the bus-stop signs and storefront notices, making portions of the text difficult to recognize. WorldGPT more faithfully preserves the original text content and character shapes, as shown in the enlarged regions.
\begin{figure}[t]
\centering
\includegraphics[width=\columnwidth,]{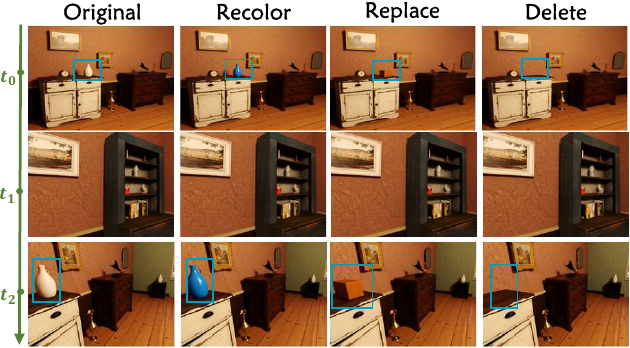}
\caption{
\textbf{Precise local object editing.}
    The camera revisits the edited region at $t_2$ after looking away at $t_1$. Edits persist upon revisiting, while unedited regions retain their appearance. Cyan boxes highlight edited regions.
}
\label{fig:edit}
\end{figure}

\begin{figure*}[ht]
\centering
\includegraphics[width=\textwidth,]{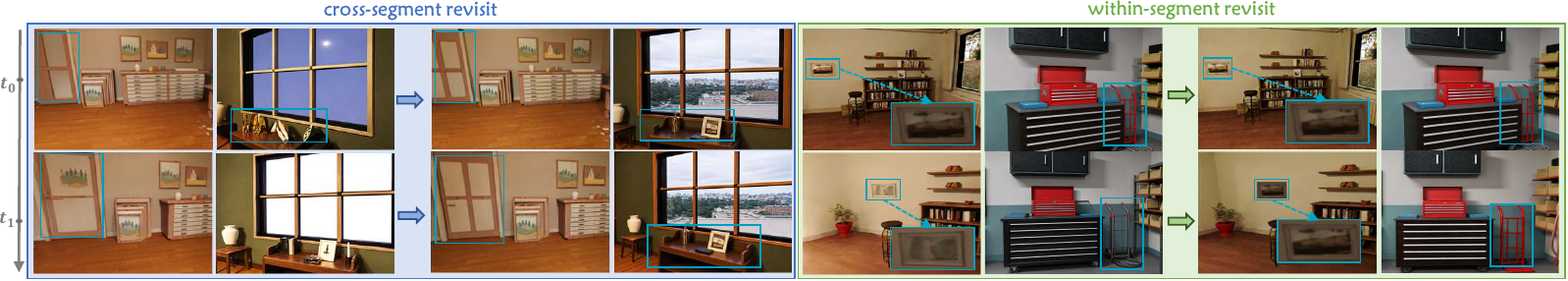}
\caption{
    \textbf{\textcolor[HTML]{4472C4}{Cross-segment} and  \textcolor[HTML]{70AD47}{within-segment} revisit consistency.} Results from the original Wan model and our method are shown to the left and right of each arrow, respectively. Cyan boxes and arrows highlight corresponding surface regions and local details. Compared with the original Wan model, our method better preserves appearance,
including surface colors, textures, and fine details across revisits.
}
\label{fig:consistency}
\end{figure*}

\paragraph{Revisit-Consistent generation.}
We consider two forms of revisits: Within a segment, the camera returns to a previously observed surface; Across segments, trajectories $A$ and $B$ observe overlapping regions, with $A$ providing appearance guidance for $B$. As shown in
Fig.~\ref{fig:consistency}, our method maintains consistent surface appearance in both settings.

\begin{figure}[t]
\centering
\includegraphics[width=\columnwidth,]{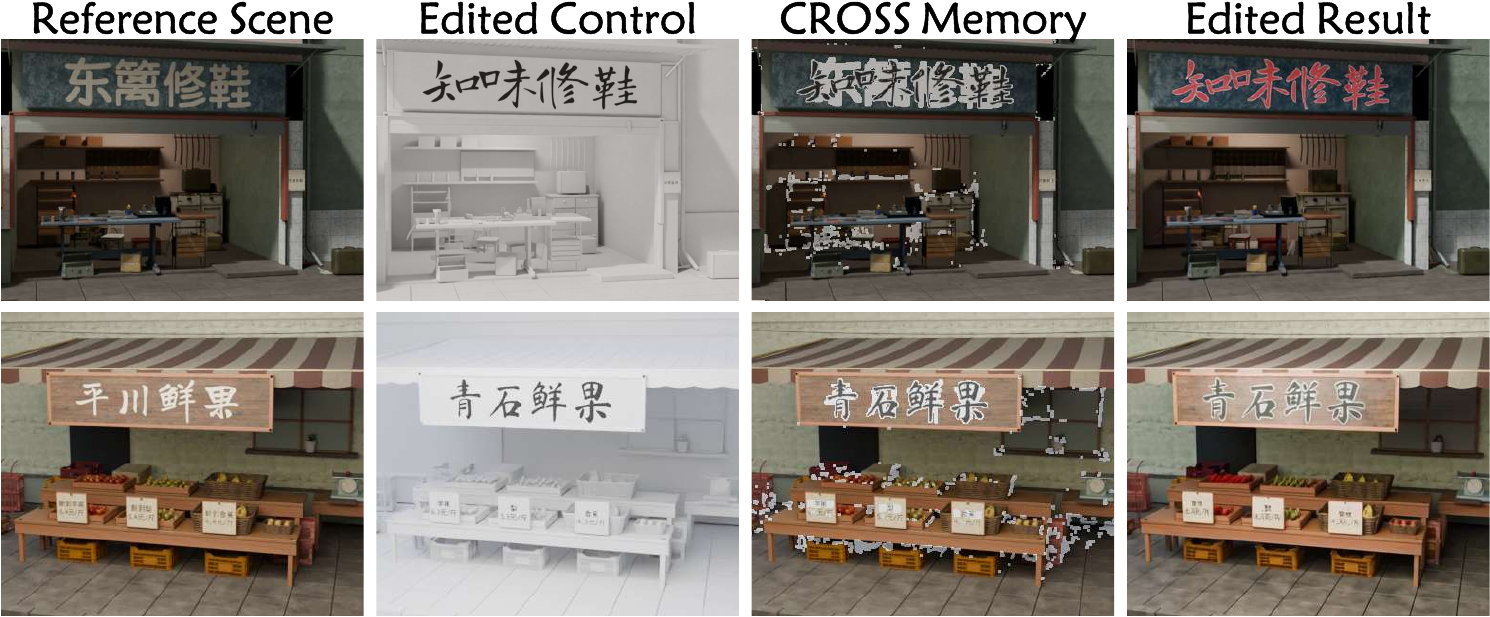}
\caption{
 \textbf{Precise local text editing.}
    CROSS memory preserves reference appearance, while the edited control specifies new text. The result follows the edit, preserving surrounding appearance.
}
\label{fig:edit_text}
\end{figure}

\paragraph{Precise local editing.}
Figure~\ref{fig:edit_text} illustrates text editing. We modify the text in the executable world and render an edited white control. CROSS memory retains reference appearance outside the
changed regions, allowing the model to generate new text while preserving the surrounding scene.

We further apply the same editing framework to objects, as shown in Figure~\ref{fig:edit}. For replacement and deletion, we modify the scene geometry and render the edited white control; the edited region is excluded from the original-scene memory. For recoloring, the white geometry remains unchanged, and the desired color is provided through CROSS memory.

\subsection{Quantitative Evaluation}
\label{sec:quantitative}
\paragraph{Input-Faithful Preservation.}
We evaluate fine-grained input preservation using landmark accuracy, text recognition, and regional appearance similarity, as summarized in Table~\ref{tab:precision}. To assess hand alignment, we independently detect 21 two-dimensional hand landmarks in reference and generated frames using MediaPipe Hands~\cite{zhang2020mediapipe}. We match corresponding hands using reference hand masks and measure distance between generated landmarks and their reference counterparts. To account for differences in hand size, these distances are divided by the longer side of the reference hand-mask bounding box. We compute PCK~\cite{yang2013articulated} as the percentage of landmarks whose positional error does not exceed 5\% of this bounding-box length. NME measures the average positional error of the five fingertips, expressed as a percentage of the same length. Higher PCK and lower NME indicate closer alignment with the reference hand configuration.

Text preservation is measured using character error rate
(CER)~\cite{nist2017trait} and exact match (EM) after string normalization. CER is the total character-level edit distance divided by the total number of reference characters, while EM is the percentage of text regions for which the recognized text exactly matches the annotation. The recognized text is obtained using OCR, which converts text in images into character sequences~\cite{long2021scene}. We first apply OCR to the annotated text regions in the reference frames and retain only those whose recognized text exactly matches
the annotation. We then apply OCR to the corresponding generated regions and compare the recognized text with the annotations. For all methods, CER and EM are reported as percentages on this same subset of OCR-readable reference regions. We additionally compute SSIM~\cite{wang2004ssim} within the reference hand and text masks; higher values indicate greater local visual similarity. Our method achieves higher SSIM than Wan in both regions.
\begin{table}[t]
    \centering
    \renewcommand{\arraystretch}{1.15}
    \setlength{\tabcolsep}{3pt}
    \resizebox{\columnwidth}{!}{%
        \begin{tabular}{lcccccc}
            \toprule
            \multicolumn{1}{c}{\multirow{2}{*}{Method}}
            & \multicolumn{3}{c}{Hand}
            & \multicolumn{3}{c}{Text} \\
            \cmidrule(lr){2-4}
            \cmidrule(lr){5-7}
            & PCK $\uparrow$
            & NME $\downarrow$
            & SSIM $\uparrow$
            & CER $\downarrow$
            & EM $\uparrow$
            & SSIM $\uparrow$ \\
            \midrule
            VAE
            & 88.82 & 2.39 & 0.9597
            & 13.87 & 74.03 & 0.9293 \\
            Wan
            & 45.52 & 7.57 & 0.7787
            & 29.27 & 54.68 & 0.7155 \\
            \rowcolor{oursblue}
            \textbf{Ours}
            & \textbf{66.79} & \textbf{4.96} & \textbf{0.8868}
            & \textbf{21.85} & \textbf{65.03} & \textbf{0.8340} \\
            \bottomrule
        \end{tabular}%
    }
    \caption{\textbf{Quantitative evaluation of hand and text preservation.} Results of VAE reconstruction, the original Wan model, and Ours on hand and text preservation.}
    \label{tab:precision}
\end{table}

\paragraph{Revisit consistency.}
We measure consistency using RGB MAE on the $[0,255]$ scale; lower is better. \emph{Cross-segment MAE} compares valid pixels in trajectory $B$ with the same surface points in trajectory $A$. \emph{Within-segment MAE (All)} compares observations of the same surface point within $B$ before and after it leaves view for at least eight consecutive frames. \emph{Within-segment MAE (Initially Unseen)} restricts this comparison to points not visible in the first frame of $B$.

We evaluate static and dynamic scenes separately using correspondences derived from scene geometry and camera poses. For dynamic scenes, we account for rigid motion and nonrigid deformation, including human motion. For each metric, all methods use the same valid surface correspondences and evaluation scenes within each group. Scores are computed per scene and then averaged across scenes.

Table~\ref{tab:consistency} compares the rendered ground truth
(GT), Wan Original, and our method. Wan generates both segments in
SELF mode, whereas our method generates segment $B$ using
cross-segment memory from segment $A$. GT errors can be nonzero
because surface appearance may vary with viewpoint and illumination.
Our method achieves lower MAE than Wan across all metrics. In
particular, cross-segment MAE decreases from 17.40 to 6.10 on static
scenes and from 16.23 to 6.17 on dynamic scenes, indicating improved
appearance consistency across segments.
\begin{table}[t]
    \centering
    \setlength{\tabcolsep}{3pt}
    \renewcommand{\arraystretch}{1.15}
    \resizebox{\columnwidth}{!}{%
        \begin{tabular}{@{}ccccccc@{}}
            \toprule
            \multirow{3}{*}{Method}
            & \multicolumn{2}{c}{
                \multirow{2}{*}{Cross-segment MAE $\downarrow$}}
            & \multicolumn{4}{c}{Within-segment MAE $\downarrow$} \\
            \cmidrule(lr){4-7}
            & \multicolumn{2}{c}{}
            & \multicolumn{2}{c}{All}
            & \multicolumn{2}{c}{Initially Unseen} \\
            \cmidrule(lr){2-3}
            \cmidrule(lr){4-5}
            \cmidrule(lr){6-7}
            & Static & Dynamic
            & Static & Dynamic
            & Static & Dynamic \\
            \midrule
            GT   & 3.51 & 4.97 & 5.01 & 7.06 & 8.52 & 11.56 \\
            Wan  & 17.40    & 16.23    & 14.26    & 19.41    & 19.68    & 23.66     \\
            \rowcolor{oursblue}
            Ours & \textbf{6.10}    & \textbf{6.17}    & \textbf{7.54}    & \textbf{8.57}    & \textbf{12.03}    & \textbf{13.56}     \\
            \bottomrule
        \end{tabular}%
    }
    \caption{\textbf{Appearance consistency.}
    Cross-segment and within-segment revisit results on static and dynamic scenes. Within-segment results include all revisited surfaces and those initially unseen in trajectory B. Lower MAE indicates better consistency.}
    \label{tab:consistency}
\end{table}

\subsection{Ablation Study}
\paragraph{Effect of CROSS memory.}
We evaluate CROSS memory by generating segment $B$ with and without memory from $A$, using the same model and sampling settings. Table~\ref{tab:ablation_cross_memory} shows that CROSS memory reduces cross-segment MAE from 8.51 to 6.10 for static scenes and from
7.67 to 6.17 for dynamic scenes, relative reductions of 28.3\% and 19.6\%, respectively. Within-segment MAE also decreases from 8.21 to 7.54 and from 9.05 to 8.57, respectively. These results show that memory from $A$ helps preserve appearance in $B$.
\begin{table}[t]
    \centering
    \footnotesize
    \setlength{\tabcolsep}{3pt}
    \begin{tabular}{c cc cc}
        \toprule
        \multirow{2}{*}{CROSS memory}
        & \multicolumn{2}{c}{Cross-segment MAE $\downarrow$}
        & \multicolumn{2}{c}{Within-segment MAE $\downarrow$} \\
        \cmidrule(lr){2-3}
        \cmidrule(lr){4-5}
        & Static & Dynamic & Static & Dynamic \\
        \midrule
        & 8.51 & 7.67 & 8.21 & 9.05 \\
        \rowcolor{oursblue}
        \checkmark & \textbf{6.10} & \textbf{6.17} & \textbf{7.54} & \textbf{8.57} \\
        \bottomrule
    \end{tabular}
    \caption{
        \textbf{Ablation of CROSS memory for revisit consistency.}
        The checkmark indicates that memory from the preceding
        A segment is provided when generating the B segment.
        Results are reported separately for static and dynamic scenes.
    }
    \label{tab:ablation_cross_memory}
\end{table}
\section{Conclusion}
\label{sec:conclusion}
We presented WorldGPT for input-faithful and revisit-consistent video synthesis from executable 3D worlds, alongside a dataset suite of over 24K examples. Region-aware flow-matching supervision strengthens text and hand preservation, while geometry-addressed appearance memory aligns and reuses historical appearance through known surface correspondences without estimating geometry from generated videos. Experiments demonstrate text and hand fidelity and reduced revisit errors in both static and dynamic scenes, with qualitative results showing precise local text and object editing. These results highlight the dual role of executable worlds in specifying input structures and maintaining generated appearance across revisits and viewpoints.

\section*{LLM Usage Statement}
We used GPT-6/Astra to assist with the development of Blender scenes and rendering scripts, and to polish the writing of this paper. The authors reviewed the resulting code and text.
{\small
\bibliographystyle{ieeenat_fullname}
\bibliography{main}

@misc{ricouard2026astra,
  author = {Ricouard, Thomas},
  title = {Architectural Visualization with {Astra}},
  howpublished = {OpenAI Developers Blog},
  year = {2026},
  month = sep,
  day = {4},
  url = {https://developers.openai.com/blog/architectural-visualization-with-astra}
}

@inproceedings{hu2024scenecraft,
  author = {Hu, Ziniu and Iscen, Ahmet and Jain, Aashi and Kipf, Thomas and Yue, Yisong and Ross, David A. and Schmid, Cordelia and Fathi, Alireza},
  title = {{SceneCraft}: An {LLM} Agent for Synthesizing {3D} Scenes as {Blender} Code},
  booktitle = {Proceedings of the 41st International Conference on Machine Learning (ICML)},
  series = {Proceedings of Machine Learning Research},
  volume = {235},
  pages = {19252--19282},
  year = {2024},
  publisher = {PMLR},
  url = {https://proceedings.mlr.press/v235/hu24g.html}
}

@inproceedings{liang2025diffusionrenderer,
  author = {Liang, Ruofan and Gojcic, Zan and Ling, Huan and Munkberg, Jacob and Hasselgren, Jon and Lin, Chih-Hao and Gao, Jun and Keller, Alexander and Vijaykumar, Nandita and Fidler, Sanja and Wang, Zian},
  title = {Diffusion Renderer: Neural Inverse and Forward Rendering with Video Diffusion Models},
  booktitle = {Proceedings of the IEEE/CVF Conference on Computer Vision and Pattern Recognition (CVPR)},
  month = jun,
  year = {2025},
  pages = {26069--26080},
  url = {https://openaccess.thecvf.com/content/CVPR2025/html/Liang_Diffusion_Renderer_Neural_Inverse_and_Forward_Rendering_with_Video_Diffusion_CVPR_2025_paper.html}
}

@inproceedings{bai2025syncammaster,
 author = {Bai, Jianhong and Xia, Menghan and Wang, Xintao and Yuan, Ziyang and Liu, Zuozhu and Hu, Haoji and Wan, Pengfei and Zhang, Di},
 booktitle = {International Conference on Learning Representations (ICLR)},
 pages = {58038--58060},
 title = {{SynCamMaster}: Synchronizing Multi-Camera Video Generation from Diverse Viewpoints},
 url = {https://proceedings.iclr.cc/paper_files/paper/2025/file/9232d474be0a4e5f1e1bcb0765f17f9a-Paper-Conference.pdf},
 year = {2025}
}

@article{wang2026worlddirector,
  title = {{WorldDirector: Building Controllable World Simulators with Persistent Dynamic Memory}},
  author = {Wang, Hanlin and Ouyang, Hao and Wang, Qiuyu and Wang, Wen and Bai, Qingyan and Cheng, Ka Leong and Yu, Yue and Li, Yixuan and Meng, Yihao and Liu, Zichen and Zeng, Yanhong and Shen, Yujun and Chen, Qifeng},
  journal = {arXiv preprint arXiv:2607.02517},
  year = {2026},
  url = {https://arxiv.org/abs/2607.02517}
}

@inproceedings{hoque2026egodex,
 author = {Hoque, Ryan and Huang, Peide and Yoon, David J. and Sivapurapu, Mouli and Zhang, Jian},
 booktitle = {International Conference on Learning Representations (ICLR)},
 pages = {4218--4237},
 title = {{EgoDex}: Learning Dexterous Manipulation from Large-Scale Egocentric Video},
 url = {https://proceedings.iclr.cc/paper_files/paper/2026/file/07fcc6e2b89439d3ee5ab60939aaa6a0-Paper-Conference.pdf},
 year = {2026}
}

@article{xu2026proxy2world,
  title = {{Proxy2World: Learning to Generate Worlds From Lightweight Proxies without Seeing Them}},
  author = {Xu, Hongli and Yan, Weilong and Wang, Anbang and Zou, Chunyu and Hong, Siyu and Huang, Jingwei},
  journal = {arXiv preprint arXiv:2609.35023},
  year = {2026},
  url = {https://arxiv.org/abs/2609.35023}
}

@inproceedings{xiao2025worldmem,
 author = {Xiao, Zeqi and Lan, Yushi and Zhou, Yifan and Ouyang, Wenqi and Yang, Shuai and Zeng, Yanhong and Pan, Xingang},
 booktitle = {Advances in Neural Information Processing Systems (NeurIPS)},
 doi = {10.52202/085713-1659},
 pages = {49632--49652},
 publisher = {Curran Associates, Inc.},
 title = {{WorldMem}: Long-term Consistent World Simulation with Memory},
 url = {https://proceedings.neurips.cc/paper_files/paper/2025/file/470629a47e2d65ce0606c40055df5d26-Paper-Conference.pdf},
 volume = {38},
 year = {2025}
}

@inproceedings{li2025vmem,
  author = {Li, Runjia and Torr, Philip and Vedaldi, Andrea and Jakab, Tomas},
  title = {{VMem}: Consistent Interactive Video Scene Generation with Surfel-Indexed View Memory},
  booktitle = {Proceedings of the IEEE/CVF International Conference on Computer Vision (ICCV)},
  pages = {25690--25699},
  year = {2025},
  url = {https://openaccess.thecvf.com/content/ICCV2025/html/Li_VMem_Consistent_Interactive_Video_Scene_Generation_with_Surfel-Indexed_View_Memory_ICCV_2025_paper.html}
}

@misc{shen2026lyra2,
  title = {{Lyra 2.0: Explorable Generative 3D Worlds}},
  author = {Shen, Tianchang and Bahmani, Sherwin and He, Kai and Srinivasan, Sangeetha Grama and Cao, Tianshi and Ren, Jiawei and Li, Ruilong and Wang, Zian and Sharp, Nicholas and Gojcic, Zan and Fidler, Sanja and Huang, Jiahui and Ling, Huan and Gao, Jun and Ren, Xuanchi},
  year = {2026},
  howpublished = {Accepted to SIGGRAPH Asia 2026},
  url = {https://nv-tlabs.github.io/Project-Lyra/}
}

@article{yang2026gear,
  author = {Yang, Zesong and Chen, Weikai and Cui, Liyuan and Jiang, Lutao and Zhang, Runze and Yin, Yingda and Huang, Xiaoyang and Yan, Kai and Luo, Keyang and Zheng, Wangguandong and Wang, Xin and Bao, Hujun and Cui, Zhaopeng},
  title = {Geometry as Address: Routing Attention to Visual Memory for Long-Horizon Camera-Controlled Video Generation},
  journal = {arXiv preprint arXiv:2609.34722},
  year = {2026},
  url = {https://arxiv.org/abs/2609.34722}
}

@misc{openai2026gpt6astra,
  author = {{OpenAI}},
  title = {{GPT-6 Astra}: A New Generation of Intelligence},
  howpublished = {OpenAI},
  year = {2026},
  url = {https://openai.com/index/gpt-6-astra/},
  note = {Accessed: November 16, 2026}
}

@article{chen2026video,
  title = {{Video Models as Native 4D Renderers: World-Grounded Conditioning from Animated Mesh}},
  author = {Chen, Junhao and Chen, Mingjin and Zhang, Henghaofan and Chen, Minglin and Fan, Liaoyuan and Zhang, Boran and Zhang, Saining and Sun, Mingze and Zhao, Hao and Huang, Ruqi and Li, Zhihao and Wang, Yufei},
  journal = {arXiv preprint arXiv:2608.00094},
  year = {2026},
  url = {https://arxiv.org/abs/2608.00094}
}

@article{yu2026mosaicmem,
  author = {Wei Yu and Runjia Qian and Yumeng Li and Liquan Wang and Songheng Yin and Sri Siddarth Chakaravarthy P and Dennis Anthony and Yang Ye and Yidi Li and Weiwei Wan and Animesh Garg},
  title = {{MosaicMem}: Hybrid Spatial Memory for Controllable Video World Models},
  journal = {arXiv preprint arXiv:2603.17117},
  year = {2026},
  url = {https://arxiv.org/abs/2603.17117}
}

@article{yang2013articulated,
  author = {Yang, Yi and Ramanan, Deva},
  title = {Articulated Human Detection with Flexible Mixtures of Parts},
  journal = {IEEE Transactions on Pattern Analysis and Machine Intelligence},
  year = {2013},
  month = dec,
  volume = {35},
  number = {12},
  pages = {2878--2890},
  doi = {10.1109/TPAMI.2012.261},
  url = {https://doi.org/10.1109/TPAMI.2012.261}
}

@inproceedings{zhang2020mediapipe,
  author = {Fan Zhang and Valentin Bazarevsky and Andrey Vakunov
          and Andrei Tkachenka and George Sung
          and Chuo-Ling Chang and Matthias Grundmann},
  title = {{MediaPipe Hands}: On-device Real-time Hand Tracking},
  booktitle = {Workshop on Computer Vision for Augmented and Virtual Reality (CV4ARVR), IEEE/CVF Conference on Computer Vision and Pattern Recognition (CVPR)},
  year = {2020},
  url = {https://xr.cornell.edu/workshop/2020/papers}
}

@techreport{nist2017trait,
  author = {Godil, Afzal A. and Grother, Patrick J. and Ngan, Mei L.},
  title = {The Text Recognition Algorithm Independent Evaluation ({TRAIT})},
  institution = {National Institute of Standards and Technology},
  type = {NIST Interagency/Internal Report},
  number = {8199},
  address = {Gaithersburg, MD},
  year = {2017},
  month = dec,
  doi = {10.6028/NIST.IR.8199},
  url = {https://doi.org/10.6028/NIST.IR.8199}
}

@article{wang2004ssim,
  author = {Wang, Zhou and Bovik, Alan C. and Sheikh, Hamid R. and Simoncelli, Eero P.},
  title = {Image Quality Assessment: From Error Visibility to Structural Similarity},
  journal = {IEEE Transactions on Image Processing},
  volume = {13},
  number = {4},
  pages = {600--612},
  year = {2004},
  doi = {10.1109/TIP.2003.819861},
  url = {https://doi.org/10.1109/TIP.2003.819861}
}

@article{long2021scene,
  author = {Long, Shangbang and He, Xin and Yao, Cong},
  title = {Scene Text Detection and Recognition: The Deep Learning Era},
  journal = {International Journal of Computer Vision},
  year = {2021},
  volume = {129},
  number = {1},
  pages = {161--184},
  doi = {10.1007/s11263-020-01369-0},
  url = {https://doi.org/10.1007/s11263-020-01369-0}
}

@inproceedings{tuo2024anytext,
 author = {Tuo, Yuxiang and Xiang, Wangmeng and He, Jun-Yan and Geng, Yifeng and Xie, Xuansong},
 booktitle = {International Conference on Learning Representations (ICLR)},
 pages = {56783--56799},
 title = {{AnyText}: Multilingual Visual Text Generation and Editing},
 url = {https://proceedings.iclr.cc/paper_files/paper/2024/file/fb8e5f198c7a5dcd48860354e38c0edc-Paper-Conference.pdf},
 year = {2024}
}

@article{tuo2024anytext2,
  author = {Tuo, Yuxiang and Geng, Yifeng and Bo, Liefeng},
  title = {{AnyText2}: Visual Text Generation and Editing With Customizable Attributes},
  journal = {arXiv preprint arXiv:2411.15245},
  year = {2024},
  url = {https://arxiv.org/abs/2411.15245}
}

@inproceedings{lu2024handrefiner,
  author = {Lu, Wenquan and Xu, Yufei and Zhang, Jing and Wang, Chaoyue and Tao, Dacheng},
  title = {{HandRefiner}: Refining Malformed Hands in Generated Images by Diffusion-based Conditional Inpainting},
  booktitle = {Proceedings of the 32nd ACM International Conference on Multimedia (ACM MM)},
  year = {2024},
  pages = {7085--7093},
  publisher = {Association for Computing Machinery},
  doi = {10.1145/3664647.3680693},
  url = {https://doi.org/10.1145/3664647.3680693}
}

@misc{aigc_apps_VideoX_Fun_2026,
  author    = {{aigc-apps}},
  title     = {{VideoX-Fun}: A Video Generation Pipeline for Diffusion Transformer},
  year      = {2026},
  publisher = {GitHub},
  url       = {https://github.com/aigc-apps/VideoX-Fun}
}
}
\clearpage
\setcounter{page}{1}
\maketitlesupplementary
\appendix

\section{Dataset and Training Configuration}
\label{app:training_config}

\paragraph{Dataset construction and composition.}
Our dataset combines executable Blender worlds with real
hand videos curated from EgoDex, covering consistency,
text, and hands. All videos contain 81 frames at 16 fps
with a resolution of $576\times320$. We use GPT-6/Astra to assist with scene programming and rendering automation. Total development usage is estimated at approximately 3.8 billion tokens.
Rendering is performed using 28 NVIDIA A800 GPUs with 80 GB of memory each, taking approximately
30 days of wall-clock time.

The consistency subset contains 6,313 static and 1,150
dynamic world examples. Each example provides two camera
trajectories, $A$ and $B$, with corresponding textured
and white-model videos. The trajectories revisit previously
observed regions within a segment and observe shared
surfaces across segments. Dynamic worlds additionally include animated objects,
extending revisit consistency evaluation to dynamic scenes.

The text subset contains 5,110 clips from diverse everyday
scenes, including public spaces, indoor environments,
and workshops. Each scene provides approximately 50 samples
with variations in text content and appearance, enabling
aligned source--target pairs for text editing.
The hand subset contains 10,000 clips curated from
continuous EgoDex segments with visible hand activity.
Both subsets provide per-frame region masks for targeted
supervision.

Table~\ref{tab:dataset_statistics} summarizes the
24,030 examples, comprising 21,629 training and
2,401 evaluation samples. Each consistency example
counts as one trajectory pair.
\begin{table}[!ht]
    \centering
    \begin{tabular}{lrrr}
        \toprule
        Category & Train & Eval & Total \\
        \midrule
        Static consistency  & 5,682 & 631   & 6,313  \\
        Dynamic consistency & 2,347 & 260   & 2,607  \\
        Text                & 4,600 & 510   & 5,110  \\
        Hands               & 9,000 & 1,000 & 10,000 \\
        \midrule
        \rowcolor{oursblue}
        \textbf{Total} & \textbf{21,629} & \textbf{2,401}
                       & \textbf{24,030} \\
        \bottomrule
    \end{tabular}
    \caption{\textbf{Dataset composition and training/evaluation splits.} We report the number of
    samples in the training and evaluation splits for each category
    and subset, together with the overall totals.}
    \label{tab:dataset_statistics}
\end{table}

\paragraph{Offline preprocessing.}
We cache video latents and conditioning features to avoid
repeated encoding during training. For world scenes, we
additionally construct geometry-aligned appearance memory
with validity masks. Text and hand samples include region
masks for supervision, while eligible text samples also
provide edit memory. Separately, we precompute pixel
correspondences for consistency evaluation.
Table~\ref{tab:precomputed_data} summarizes these outputs.
\begin{table}[t]
\centering
\small
\begin{tabularx}{\linewidth}{@{}lX@{}}
\toprule
Directory & Contents \\
\midrule
\texttt{encoded}
& World video latents, conditioning features, and aligned
appearance memory with validity masks. \\

\texttt{encoded\_clips}
& Text and hand video latents, conditioning features,
and region masks. \\

\texttt{edit\_memory\_text}
& Text edit memory and validity masks. \\

\texttt{pixel\_maps}
& Pixel correspondences and validity masks for evaluation. \\
\bottomrule
\end{tabularx}
\caption{\textbf{Precomputed data directories and their contents.}}
\label{tab:precomputed_data}
\end{table}

\paragraph{Training setup.}
We fine-tune Wan2.2-Fun-A14B-Control using rank-16 LoRA
on self-attention projections and a learned SELF/CROSS
mode embedding, keeping the pretrained weights frozen.
The high- and low-noise experts are trained separately,
each using three GPUs. Each update combines one world,
one text, and one hand video. World samples alternate
between SELF and CROSS modes. We use the global
flow-matching loss, augmented with region supervision
for text and hands. Table~\ref{tab:training_config}
summarizes the configuration.
\begin{table}[t]
\centering
\small
\begin{tabular}{ll}
\toprule
Parameter & Value \\
\midrule
Resolution / frames & $576\times320$ / 81 \\
Steps / GPUs & 10,000 / $3$ \\
Batch size & 3 \\
Optimizer & AdamW \\
Learning rate / weight decay & $10^{-4}$ / $0.01$ \\
Gradient clipping & $1.0$ \\
LoRA rank / targets & 16 / Q, K, V, O \\
Precision & BF16; FP32 trainable weights \\
Gradient checkpointing & Enabled \\
Noise boundary & $t=875$ \\
CROSS memory mix & $1:1$ cross-trajectory/history \\
Text edit probability & $0.5$ \\
Region weight $\lambda$ & $2$ \\
Seed / save interval & 42 / 1,000 steps \\
\bottomrule
\end{tabular}
\caption{\textbf{Training hyperparameters.}
Steps and batch size are reported per expert.}
\label{tab:training_config}
\end{table}

\paragraph{Inference settings.}
We use the checkpoints after 10,000 training steps per
expert. Unless otherwise stated, videos are generated
using 20 sampling steps, a guidance scale of 5, and
random seed 42. The Wan baseline and our model use
the same sampling settings. SELF uses no appearance
memory, while CROSS additionally receives the specified
appearance memory.

\section{Qualitative Results on Dynamic Scenes}
\label{app:dynamic_cases}
\begin{figure}[!t]
\centering
\includegraphics[width=\columnwidth,]{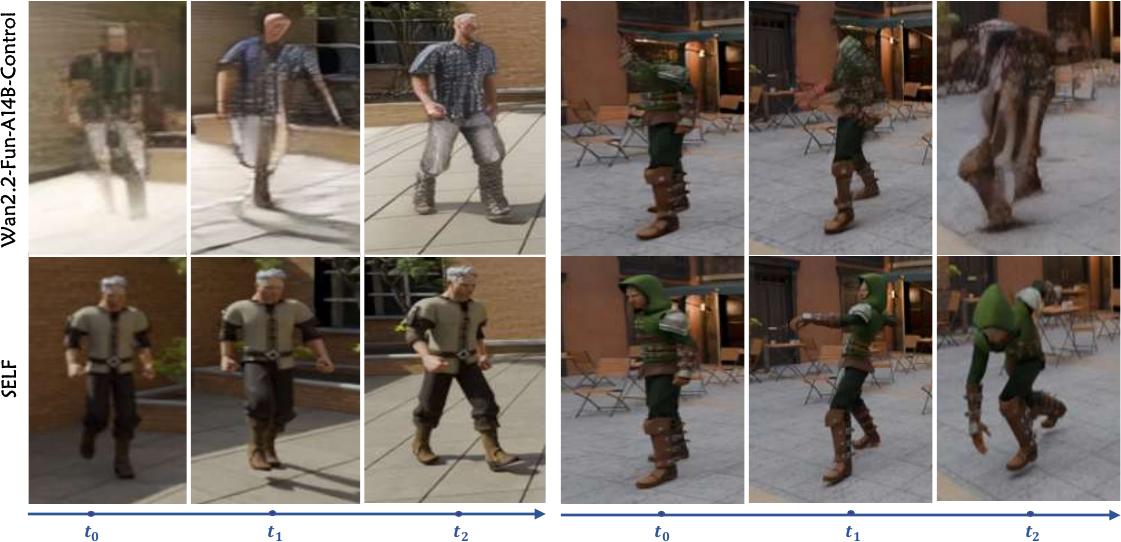}
\caption{
\textbf{Moving-human appearance consistency.}
    Compared with the Wan baseline, our model better preserves character appearance and body structure. Arrows indicate temporal progression.
}
\label{fig:dynamic_person}
\end{figure}

\begin{figure*}[!ht]
\centering
\includegraphics[width=\textwidth,]{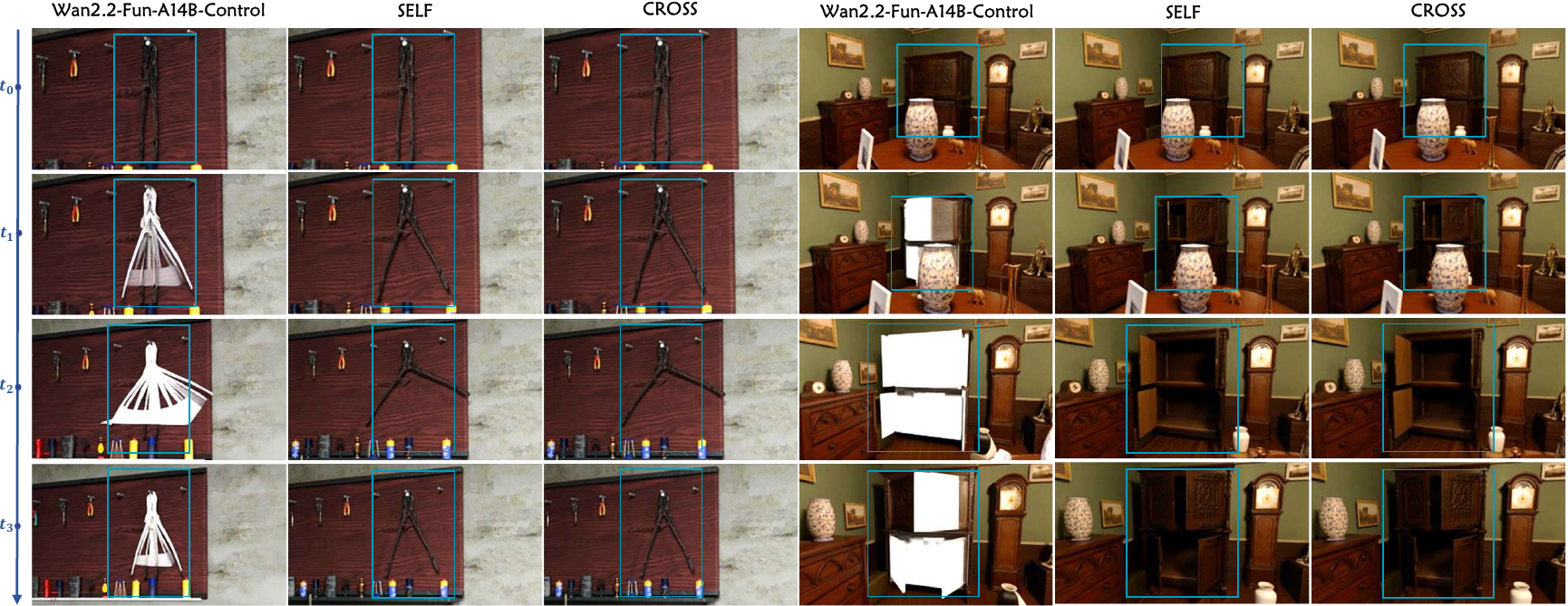}
\caption{\textbf{Moving-object appearance consistency.}
The left arrow indicates temporal progression ($t_0,t_1,\ldots$).
Wan2.2-Fun-A14B-Control denotes the pretrained baseline; SELF and CROSS denote our
model without memory and with appearance memory from trajectory $A$,
respectively. Cyan boxes highlight moving objects.}
\label{fig:dynamic}
\end{figure*}

Figure~\ref{fig:dynamic} compares the pretrained
Wan2.2-Fun-A14B-Control baseline with our model in SELF and CROSS
modes on dynamic scenes. The baseline exhibits appearance drift
during object motion: the bolt cutters develop white, duplicated
structures as their handles move, while the cabinet loses its
dark wooden appearance as its doors open. Our model better
preserves these objects' materials and structures throughout
the motion.
We additionally present human motion examples in
Figure~\ref{fig:dynamic_person}. The baseline exhibits changes in
clothing appearance and distorted body structures across frames.
Our model in SELF mode better preserves the character's appearance
and body structure during motion, demonstrating improved consistency without cross-trajectory appearance memory.

\section{Analysis of Direct RGB Warping}
\label{app:rgb_warp}
This analysis examines whether the improved consistency of our model is limited to regions whose appearance can be directly copied from
segment $A$, or extends to regions without a valid RGB projection from $A$. We first measure the coverage of direct RGB warping from $A$ to $B$, and then evaluate revisit consistency specifically outside this coverage.

Using the same geometric correspondences as our memory construction, we project RGB observations from segment $A$ onto the views of segment $B$. Warp coverage is defined as the percentage of pixels in $B$ that receive a valid RGB projection from $A$. Pixels without a valid projection remain unfilled. This measures how much of the target views can be populated by direct appearance transfer.

To evaluate consistency beyond directly transferred appearance, we select revisited surface points within segment $B$ for which
neither observation receives a valid RGB projection from $A$. Thus, the appearance at these evaluation points cannot be obtained by direct RGB warping from $A$. As in the main evaluation, a revisit requires the surface to have been out of view for at least eight consecutive frames. We compute within-segment RGB MAE between the
two observations, using the same valid correspondences for all methods. Scores are averaged per scene and then across scenes with valid evaluation points.

\begin{figure*}[!t]
    \centering
    \includegraphics[width=\textwidth]{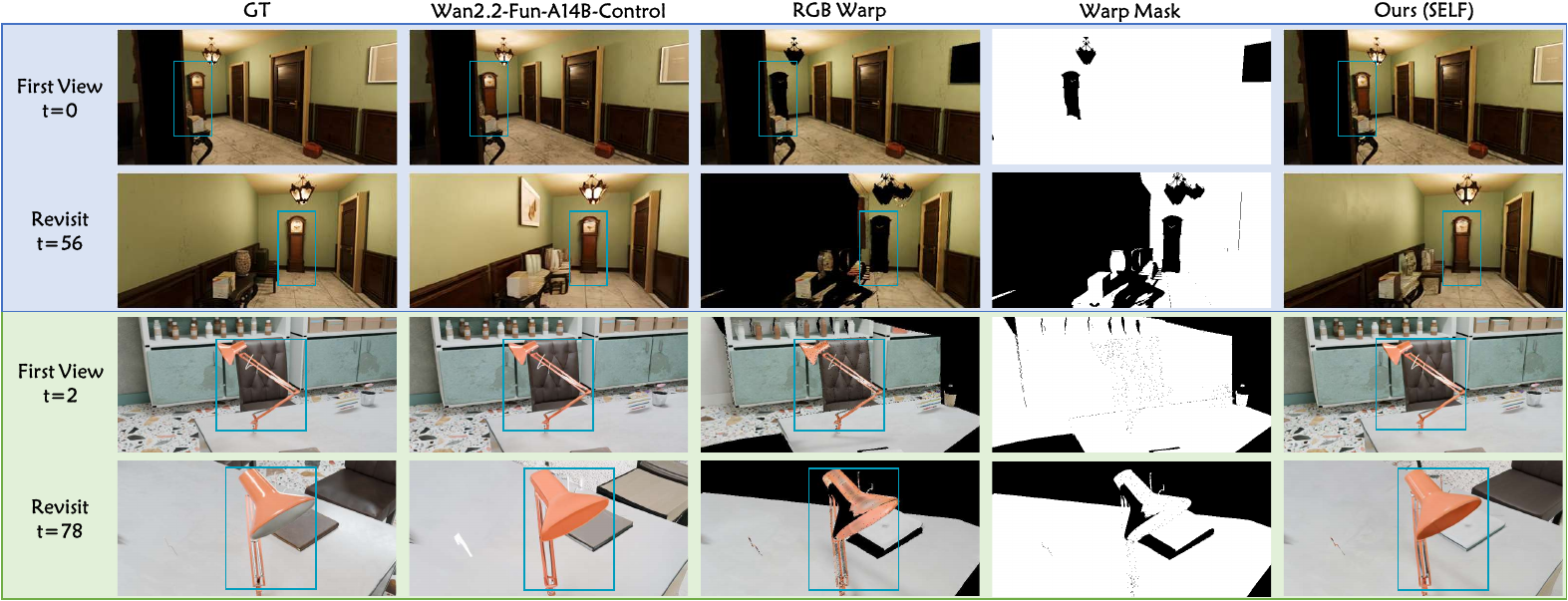}
    \caption{
        \textbf{Direct RGB warping and revisit consistency.}
        The upper two rows show a \textcolor[HTML]{4472C4}{static} scene, and the lower two
        rows show a \textcolor[HTML]{70AD47}{dynamic} scene. Each pair of rows presents an
        earlier observation and a later revisit in segment $B$.
        Black pixels
        in RGB warp and warp mask indicate missing projections from $A$. Cyan
        boxes highlight the revisited clock and moving lamp.
    }
    \label{fig:rgb_warp}
\end{figure*}

Table~\ref{tab:rgb_warp} reports warp coverage of 70.43\% for static scenes and 84.72\% for dynamic scenes. The remaining 29.57\% and 15.28\% of target pixels, respectively, receive no projected RGB from segment $A$. Ours (B self) generates trajectory $B$ without appearance memory, whereas Ours (B cross) generates $B$ using geometry-aligned appearance memory from trajectory $A$. On the uncovered revisit regions, both modes achieve lower MAE than Wan. These results show that the consistency improvement extends beyond regions supplied with projected RGB from $A$. Figure~\ref{fig:rgb_warp} illustrates the incomplete coverage
of direct warping and the generated results.

\begin{table}[!ht]
    \centering
    \small
    \setlength{\tabcolsep}{9pt}
    \begin{tabular}{lcc}
        \toprule
        & Static & Dynamic \\
        \midrule
        Warp coverage (\%) $\uparrow$
        & 70.43 & 84.72 \\
        \midrule
        & \multicolumn{2}{c}{Uncovered-region revisit MAE $\downarrow$} \\
        GT
        & 6.48 & 6.87 \\
        Wan
        & 21.16 & 18.89 \\
        \rowcolor{oursblue}
        Ours (B\_self)
        & 12.78 & 9.28 \\
        \rowcolor{oursblue}
        Ours (B\_cross)
        & 12.60 & 9.52 \\
        \bottomrule
    \end{tabular}
    \caption{\textbf{Revisit consistency beyond RGB warp coverage.}
    Coverage measures RGB projections from $A$ to $B$.
    Revisit MAE evaluates consistency on surface points uncovered
    at both observations.}
    \label{tab:rgb_warp}
\end{table}

\section{Effect of region-aware supervision.} 
We examine the contribution of $\mathcal L_{\mathrm{region}}$ to preserving fine-grained hands and text. For a controlled comparison, we train two variants on the same hand and text data for 1,000 optimizer steps per expert,
keeping the initialization and training settings fixed. The variants differ only in whether the regional loss is enabled. As shown in Table~\ref{tab:ablation_region}, adding regional
supervision consistently improves all six metrics.
\begin{table}[!ht]
    \centering
    \small
    \setlength{\tabcolsep}{2.5pt}
    \renewcommand{\arraystretch}{0.9}
    \begin{tabular}{cc ccc ccc}
        \toprule
        \multirow{2}{*}{$\mathcal{L}_{\mathrm{global}}$}
        & \multirow{2}{*}{$\mathcal{L}_{\mathrm{region}}$}
        & \multicolumn{3}{c}{Hand}
        & \multicolumn{3}{c}{Text} \\
        \cmidrule(lr){3-5}
        \cmidrule(lr){6-8}
        & & PCK $\uparrow$
          & NME $\downarrow$
          & SSIM $\uparrow$
          & CER $\downarrow$
          & EM $\uparrow$
          & SSIM $\uparrow$ \\
        \midrule
        \checkmark & 
        & 62.26 & 5.75 & 0.8658
        & 25.16 & 61.46 & 0.8127 \\
        \rowcolor{oursblue}
        \checkmark & \checkmark
        & \textbf{63.06} & \textbf{5.62} & \textbf{0.8702}
        & \textbf{24.09} & \textbf{62.88} & \textbf{0.8157} \\
        \bottomrule
    \end{tabular}
    \caption{\textbf{Effect of region-aware loss supervision.}
    Checkmarks indicate enabled losses.
    Adding $\mathcal{L}_{\mathrm{region}}$ improves all metrics.
    Fingertip NME uses the common matched subset
    across both variants.}
    \label{tab:ablation_region}
\end{table}

\section{Visualization of Trajectory Memory}
\label{sec:memory_visualization}
\begin{figure*}[t]
    \centering
    \includegraphics[width=\textwidth]{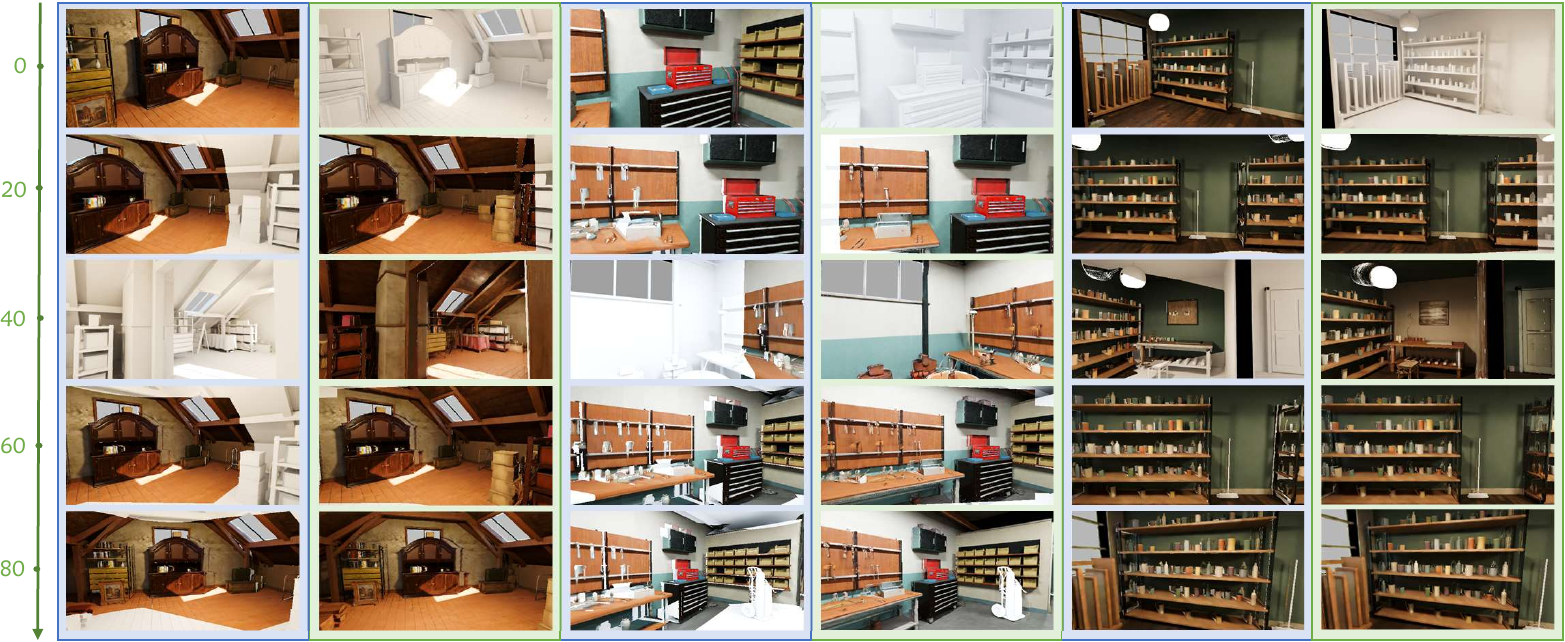}
    \caption{
         \textbf{Visualization of
        \textbf{\textcolor[HTML]{4472C4}{cross-segment}} and \textbf{\textcolor[HTML]{70AD47}{within-segment}} memory projected
        onto the white geometry control frames of trajectory B.} For each scene, the blue and green columns show appearance retrieved from trajectory A and earlier frames of trajectory B,
        respectively. White regions indicate the absence of a valid retrieved correspondence. Rows show B frames 0, 20, 40, 60, and 80.
    }
    \label{fig:memory_visualization}
\end{figure*}

Figure~\ref{fig:memory_visualization} visualizes two memory sources along trajectory B. For each scene, we project observed appearance onto the white geometry control frames of B using surface correspondences. Colored regions show appearance retrieved from the source trajectory, while regions without a valid correspondence retain their white geometry appearance.

The \textbf{A-to-B memory} uses observations from trajectory A. It illustrates which surfaces visible in B have also been observed along A, and thus can receive appearance information from the other trajectory. The \textbf{B-history memory} uses observations from earlier frames of trajectory B. For each surface visible in the current frame, it retrieves its earliest available observation strictly before the current frame. Consequently, B-history memory is empty at frame 0 and becomes available as the trajectory progresses.
The visualizations provide complementary views of the available scene history: A-to-B memory shows information transferred across trajectories, whereas B-history memory shows information previously observed within the same trajectory. White regions indicate the absence of a valid retrieved correspondence, which may result from limited visibility, occlusion, or correspondence filtering.

\end{document}